\pdfoutput=1
\documentclass[conference]{IEEEtran}
\usepackage{times}
\usepackage[numbers,sort&compress]{natbib}
\usepackage{multicol}
\usepackage{xcolor}
\usepackage{amsmath}
\usepackage{amssymb}
\usepackage{booktabs}
\usepackage{graphicx}
\usepackage[bookmarks=true]{hyperref}

\makeatletter
\let\@origmakecaption\@makecaption
\long\def\@makecaption#1#2{%
  \ifx\@captype\@IEEEtablestring%
    \setbox\@tempboxa\hbox{\normalfont\footnotesize {#1:}~#2}%
    \ifdim \wd\@tempboxa >\hsize%
      \parbox[t]{\hsize}{\normalfont\footnotesize \noindent{#1:}~#2}%
    \else%
      \hbox to\hsize{\normalfont\footnotesize\hfil\box\@tempboxa\hfil}%
    \fi%
    \@IEEEtablecaptionsepspace%
  \else%
    \@origmakecaption{#1}{#2}%
  \fi}
\makeatother

\title{ActuatorTwin: Physics-Guided Actuator Modeling for Sim-to-Real Transfer and Diagnosis}
\author{\IEEEauthorblockN{%
Chun Yuan\textsuperscript{1*},
Zhiyong He\textsuperscript{1*},
Zixuan Lu\textsuperscript{1*},
Yanjia Huang\textsuperscript{2},
Dewen Guo\textsuperscript{1},\\
Yumeng He\textsuperscript{2},
Fanlian Zeng\textsuperscript{3},
Chenfanfu Jiang\textsuperscript{2},
and Yin Yang\textsuperscript{1}}
\IEEEauthorblockA{\textsuperscript{1}University of Utah\quad
\textsuperscript{2}UCLA\quad
\textsuperscript{3}Envora}
\IEEEauthorblockA{\textsuperscript{*}Equal contribution.}}

\begin{document}
\maketitle

\begin{abstract}
Accurate actuator dynamics are essential for sim-to-real manipulation, yet standard simulators rarely capture joint nonlinearities, stiction, and directional asymmetry. Recovering these effects without external sensors is difficult because gravity, rotor inertia, and friction are tightly coupled in noisy motion. We present ActuatorTwin, a physics-guided, task-agnostic framework that identifies reusable joint dynamics from generic motions using commands and encoders. Mapping torque- and position-controlled arms into a unified torque domain, we isolate gravity via bidirectional quasi-static poses, identify rotor inertia via time integration, and train compact static and dynamic friction networks for a coupled stick-slip solver. Validation-matched Gaussian randomization covers remaining unmodeled jitter during policy training. Across Franka Research~3, SO101, and OpenManipulator-X, one frozen model per robot achieves millimeter-level rollout accuracy and sliding external force estimation without force labels, with preliminary results on cross-task sim-to-real transfer and real-failure reproduction.
\end{abstract}

\IEEEpeerreviewmaketitle

\section{Introduction}
Physics simulation provides a fast, scalable testbed for training and evaluating manipulation policies~\cite{Narang-RSS-22,Tang-RSS-23}, yet sim-to-real transfer and simulation-based failure diagnosis remain limited by unmodeled actuator dynamics~\cite{Armstrong_H_louvry_1994,Hwangbo_2019}. In tight-tolerance tasks such as dish-rack insertion or peg-in-hole assembly, unmodeled dynamic friction causes overshoot and lag during fast motion, while gravity errors and directional stiction create deadbands that stall fine alignment. These effects span torque- and position-controlled platforms and are especially severe on low-cost arms~\cite{Zhao-RSS-23} such as the SO101~\cite{knight2024soarm}. Identifying them from commands and encoders alone is hard because gravity, inertia, and friction are tightly coupled across poses and speeds.

\begin{figure}[t]
\centering
\includegraphics[width=\columnwidth]{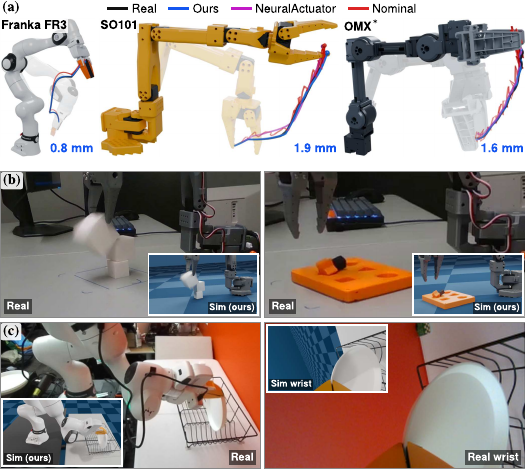}
\caption{\textbf{ActuatorTwin: trajectory fidelity and failure reproduction.} (a)~Shown validation runs achieve 0.8~mm FK-based end-effector (EE) error on FR3, 1.9~mm on SO101, and 1.6~mm on OMX$^*$ ($^*$public; means in Tables~\ref{tab:mit_benchmark}--\ref{tab:our_hardware}). (b)~SO101 cube tip-over and star-peg fall reproduced open-loop (insets). (c)~FR3 probing reproduced in scene/wrist views (insets).}
\label{fig:teaser}
\end{figure}

Existing methods rarely combine physical decomposition, nonlinear friction modeling, and task-agnostic reuse. Classical identification~\cite{Atkeson_1986,Swevers_1997}, actuator networks~\cite{Hwangbo_2019,fey2025uan}, single-joint bench models~\cite{Duclusaud_2025}, and telemetry surrogates~\cite{dou2026neuralactuator} build reusable models, yet need torque sensors, test rigs, or live telemetry (current, voltage, temperature) barring counterfactual rollouts, or use black-box residuals lacking load coupling and stick-slip. Online adaptation~\cite{KumarA-RSS-21} and real-to-sim fine-tuning~\cite{Chebotar_2019,Fox-RSS-19,Villasevil-RSS-24,he2025asap} avoid extra sensors yet overfit single policies and require fresh rollouts per task. Broad domain randomization (DR)~\cite{Peng_2018} needs no real data yet yields conservative control and obscures dynamics, while real-to-sim evaluators~\cite{pmlr-v270-li25c} tune gains per setup rather than identifying actuator physics.

\begin{figure*}[t]
\centering
\includegraphics[width=\textwidth]{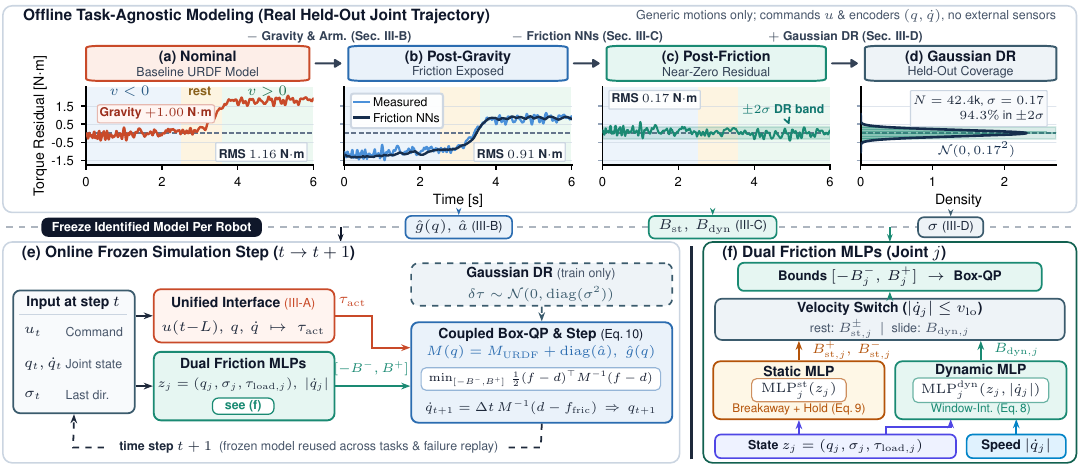}
\caption{\textbf{Overview of ActuatorTwin.} \textbf{Top (Offline Modeling):} Residual peeling on a 6\,s FR3 Joint~4 validation reversal on one vertical scale: \textbf{(a)}~nominal $r_0$ entangles $+1.00\,\mathrm{N\cdot m}$ gravity bias with friction (RMS $1.16\,\mathrm{N\cdot m}$); \textbf{(b)}~removing gravity and armature (Section~\ref{sec:gravity_armature}) exposes friction; \textbf{(c)}~learned friction (Section~\ref{sec:friction_modeling}) collapses $\epsilon$ to high-frequency jitter (RMS $0.17\,\mathrm{N\cdot m}$); \textbf{(d)}~validation $\epsilon$ ($42.4\text{k}$ samples, $\sigma=0.17\,\mathrm{N\cdot m}$, $94.3\%$ within $\pm 2\sigma$) sets Gaussian DR (Section~\ref{sec:residual_dr}). \textbf{Bottom (Online Deployment):} Frozen model in \textbf{(e)}~the coupled Box-QP step~\eqref{eq:box_qp} and \textbf{(f)}~per-joint friction MLPs.}
\label{fig:peeling}
\end{figure*}

We present ActuatorTwin (Fig.~\ref{fig:teaser}), a task-agnostic framework combining physical decomposition with residual-driven learning from commands and encoders. We map torque- and position-controlled arms into one torque domain and peel off dynamics sequentially: bidirectional quasi-static poses isolate gravity, time integration identifies rotor inertia without accelerations, and compact networks learn asymmetric stick-slip friction for a coupled Box-QP solver~\cite{Stewart_1996,Todorov_2012}. Validation-matched Gaussian randomization covers remaining jitter during training, and the identified torque balance enables sliding force estimation without force labels.

We summarize our contributions below:
\begin{itemize}\setlength{\itemsep}{1pt}\setlength{\topsep}{2pt}
\item \textbf{Unified physics-guided modeling:} We map torque- and position-controlled arms into one torque domain and separate gravity, rotor inertia, and asymmetric stick-slip friction without external sensors or telemetry.
\item \textbf{Millimeter-level fidelity and force sensing:} Compact per-joint models reach 0.75--2.08~mm FK-based EE error (RMSE/MAE) on Franka Research~3 (FR3), SO101, and OpenManipulator-X (OMX), transfer to unseen payloads via analytical gravity, and estimate sliding loads without force labels.
\item \textbf{Task-agnostic transfer and diagnosis:} One frozen model per robot transfers across tasks and replays real failures in simulation to guide fixes.
\end{itemize}

\section{Related Work}
\label{sec:related}

\emph{Actuator Dynamics Identification.}
Classical identification regresses inertia and friction from excitation runs~\cite{Atkeson_1986,Swevers_1997,Gaz_2019}. Analytical friction laws~\cite{Armstrong_H_louvry_1994,Olsson_1998} and bench servo models~\cite{Duclusaud_2025} model stiction and load dependence yet need platform-specific formulas or rigs. Learned actuator nets~\cite{Hwangbo_2019} typically need torque sensors; unsupervised nets~\cite{fey2025uan} avoid them via black-box residuals lacking payload decomposition and stick-slip bounds, while NeuralActuator~\cite{dou2026neuralactuator} needs live telemetry, barring counterfactual rollouts. We combine physical decomposition, generalized-momentum inertia~\cite{DeLuca_2005}, and stick-slip MLPs from commands and encoders.

\emph{Sim-to-Real Transfer and Failure Diagnosis.}
Broad randomization transfers without real data~\cite{Peng_2018} yet blurs actuator physics for tight assembly~\cite{Narang-RSS-22,Tang-RSS-23}. Online adaptation~\cite{KumarA-RSS-21} and real-to-sim fine-tuning~\cite{Chebotar_2019,Fox-RSS-19,Villasevil-RSS-24,he2025asap} tie alignment to single policies, while real-to-sim evaluators~\cite{pmlr-v270-li25c} tune gains per setup rather than identifying stick-slip actuators. We model each arm once from generic motions, match randomization to residuals, and reuse it across tasks and debugging.

\section{ActuatorTwin Modeling Framework}
Our modeling targets robot-side joint actuator dynamics rather than object contact physics. We take link and object inertias from URDF/CAD models, identifying flange gravity on torque arms and droop-scaled gravity on servos. To unify heterogeneous robots under one law, we write the coupled multibody torque balance [N$\cdot$m]:
\begin{equation}
\begin{aligned}
&M(q)\ddot{q} + C(q, \dot{q})\dot{q} + g(q; \theta_g) + f_{\mathrm{fric}} + \epsilon \\
&\quad = \tau_{\mathrm{act}}\big(u(t - L), q, \dot{q}\big),
\end{aligned}
\label{eq:master_dynamics}
\end{equation}
where $M(q) = M_{\mathrm{URDF}}(q) + \mathrm{diag}(a)$ combines the nominal URDF link inertia matrix with diagonal reflected rotor inertia (armature) $a$, $C(q,\dot{q})\dot{q}$ captures Coriolis and centrifugal torques, $g(q;\theta_g)$ is the gravitational torque, $f_{\mathrm{fric}}$ is the joint friction torque, and $\epsilon(t)$ is the unmodeled residual. As illustrated in Fig.~\ref{fig:peeling}(a), the nominal torque residual contains rapid high-frequency jitter superimposed on the slower dynamics, likely from gear ripple and encoder noise. We therefore model $\epsilon(t)$ as a high-frequency disturbance $\epsilon(t) = \sum_{|\omega| \ge \omega_0} A_\omega e^{i\omega t}$ with conjugate-symmetric amplitudes $A_{-\omega} = A_\omega^*$ and $\omega_0$ well above the motion and friction bandwidth.

To identify~\eqref{eq:master_dynamics} from commands $u$ and encoders $(q, \dot{q})$, we map robot interfaces into one torque domain (Section~\ref{sec:unified_interface}), peel off gravity and armature (Section~\ref{sec:gravity_armature}), learn static and dynamic friction (Section~\ref{sec:friction_modeling}), and cover residual $\epsilon$ with Gaussian randomization (Section~\ref{sec:residual_dr}; Fig.~\ref{fig:peeling}).

\subsection{Unified Actuator Interface}
\label{sec:unified_interface}
From command $u$ and latency $L$, we write $\tau_{\mathrm{act}}$ in~\eqref{eq:master_dynamics}:
\begin{align}
\tau_{\mathrm{act}}^{\mathrm{trq}} &= \mathcal{F}_{\mathrm{cmd}}\big(u(t-L)\big) + g_{\mathrm{robot}}(q) + \Delta\tau_g(q), \label{eq:iface_torque} \\
\tau_{\mathrm{act}}^{\mathrm{pos}} &= K_p\big(u(t-L) + \Delta u_g(q) - q\big) - K_d\dot{q}. \label{eq:iface_pos}
\end{align}
On torque-controlled arms (FR3) in~\eqref{eq:iface_torque}, $u$ is commanded torque, $\mathcal{F}_{\mathrm{cmd}}$ models slew limiting and filtering, and $g_{\mathrm{robot}}(q) + \Delta\tau_g(q)$ combines firmware gravity compensation with our gravity correction. For position-controlled arms (SO101, OMX) in~\eqref{eq:iface_pos}, $u$ is target angle with diagonal gains $K_p, K_d$ and optional gravity offset $\Delta u_g(q)$.

\subsection{Gravity and Armature Identification}
\label{sec:gravity_armature}
At static poses $q_k$ approached quasi-statically from opposite directions ($\dot{q} = \ddot{q} = 0$), \eqref{eq:master_dynamics} reduces to
\begin{equation}
\begin{aligned}
\tau_{\mathrm{act},k}^{\pm} &= g(q_k; \theta_g) \pm f_{\mathrm{fric}}(q_k) + \epsilon_k^{\pm}, \\
\tfrac{1}{2}\big(\tau_{\mathrm{act},k}^+ + \tau_{\mathrm{act},k}^-\big) &\approx g(q_k; \theta_g).
\end{aligned}
\label{eq:bidir_gravity}
\end{equation}
Averaging cancels symmetric stiction while least squares fits $\hat{\theta}_g$; any residual directional offset $(B_{\mathrm{st}}^+ - B_{\mathrm{st}}^-)/2$ is absorbed by the direction-conditioned friction networks. On position-controlled arms,~\eqref{eq:bidir_gravity} identifies the droop ratio $K_p^{-1}g(q;\theta_g)$, with nominal link masses (or a known payload) fixing the SI scale of $K_p$. Subtracting $\hat{g}(q) = g(q; \hat{\theta}_g)$ removes the gravity bias in Fig.~\ref{fig:peeling}(a).

Next, we identify the diagonal armature $a$ with $\hat{g}(q)$ fixed. Because command latency $L$ is coupled with armature during motion, we first estimate $L$ once offline from a resting joint's command-response onset after a command step, then evaluate $\tau_{\mathrm{act}}(s; L)$ in~\eqref{eq:master_dynamics} at $u(s - L)$. Even after removing gravity, the residual in Fig.~\ref{fig:peeling}(b) remains corrupted by high-frequency jitter $\epsilon(t)$ while inertia and friction vary slowly. We therefore integrate~\eqref{eq:master_dynamics} once from $t_0$ to $t$. Following the generalized-momentum formulation~\cite{DeLuca_2005}, the Euler-Lagrange identity $M_{\mathrm{URDF}}(q)\ddot{q} + C(q,\dot{q})\dot{q} = \frac{\mathrm{d}}{\mathrm{d}t}\big(M_{\mathrm{URDF}}(q)\dot{q}\big) - C(q,\dot{q})^\top\dot{q}$, where $(C^\top\dot{q})_j = \frac{\partial}{\partial q_j}\big(\tfrac{1}{2}\dot{q}^\top M_{\mathrm{URDF}}(q)\dot{q}\big)$, gives
\begin{equation}
\begin{aligned}
I_0(t) &:= \int_{t_0}^{t}\!\big(\tau_{\mathrm{act}}(s;L) - \hat{g} + C^\top\dot{q}\big)\,\mathrm{d}s - \big[M_{\mathrm{URDF}}\dot{q}\big]_{t_0}^{t} \\
&= \mathrm{diag}(a)\,\Delta\dot{q} + \underbrace{\int_{t_0}^{t}\!f_{\mathrm{fric}}\,\mathrm{d}s}_{\text{local linear trend}} + \underbrace{\int_{t_0}^{t}\!\epsilon\,\mathrm{d}s}_{\mathcal{O}(1/\omega_0)}.
\end{aligned}
\label{eq:momentum_integral}
\end{equation}
Here $\Delta(\cdot) := (\cdot)(t) - (\cdot)(t_0)$. Integrating once scales each high-frequency harmonic of $\epsilon(t)$ by $1/|\omega| \le 1/\omega_0$ into $\sum_{|\omega| \ge \omega_0} \frac{A_\omega}{i\omega}(e^{i\omega t} - e^{i\omega t_0})$ while preserving the low-frequency inertia and friction terms. Because smooth friction and residual gravity vary slowly with joint angle, we partition each unidirectional sliding sequence into narrow local pose regions $m$ where they are approximately constant plus linear viscous damping. Over short windows $[t_1, t_2]$ inside region $m$, window differences of~\eqref{eq:momentum_integral} satisfy
\begin{equation}
\Delta I_{0,j} \approx a_j\,\Delta\dot{q}_j + \beta_{0,m}\,\Delta t + \beta_{1,m}\,\Delta q_j,
\label{eq:armature_reg}
\end{equation}
where $\Delta t = t_2 - t_1$, $\Delta q_j = \int_{t_1}^{t_2}\dot{q}_j\,\mathrm{d}s$, and $\beta_{0,m}$ and $\beta_{1,m}$ absorb region-local constant and viscous friction. Pooling all regions $m$ of joint $j$, we estimate $\hat{a}_j$ with $\beta_{0,m}$ and $\beta_{1,m}$ via instrumental-variable regression using the reference-velocity change $\Delta\dot{q}_{\mathrm{ref},j}$ of the excitation trajectory as the instrument, then discard these local coefficients.

\subsection{Static and Dynamic Friction Modeling}
\label{sec:friction_modeling}
Subtracting the locked armature term from $I_0(t)$ isolates the friction integral without computing $\ddot{q}$:
\begin{equation}
I(t) = I_0(t) - \mathrm{diag}(\hat{a})\big(\dot{q}(t) - \dot{q}(t_0)\big) \approx \int_{t_0}^{t} f_{\mathrm{fric}}(s)\,\mathrm{d}s.
\label{eq:integral_denoise}
\end{equation}

\begin{figure}[t]
\centering
\includegraphics[width=\columnwidth]{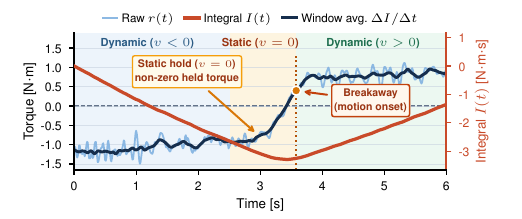}
\caption{Integral denoising on the 6\,s FR3 Joint~4 window of Fig.~\ref{fig:peeling}(b). Integrating $r(t)$ via~\eqref{eq:integral_denoise} yields piecewise-smooth $I(t)$; its centred 0.20\,s slope $\Delta I/\Delta t$ separates sliding ($v<0$, $v>0$), holds ($v=0$), and onset (training uses trailing 40\,ms).}
\label{fig:static_dynamic}
\end{figure}

As shown in Fig.~\ref{fig:static_dynamic}, $I(t)$ suppresses high-frequency noise and reveals distinct friction behavior across sliding and zero-velocity rest intervals. Friction varies with pose $q_j$, joint load torque $\tau_{\mathrm{load},j}$, and prior direction $\sigma_j \in \{-1, +1\}$, while sliding friction also depends on speed $|\dot{q}_j|$. We therefore model each joint with two compact nonnegative MLPs sharing $z_j = (q_j, \sigma_j, \tau_{\mathrm{load},j})$, with the dynamic network also taking $|\dot{q}_j|$. During unloaded identification, $\tau_{\mathrm{load}} = \hat{g}(q) + C(q,\dot{q})\dot{q}$; modeled payload gravity enters $\tau_{\mathrm{load}}$ directly without retraining.

\begin{table*}[t]
\centering
\caption{\textbf{Open-loop rollout and force estimation on the public NeuralActuator benchmark~\cite{dou2026neuralactuator}.} 4-seed test means on all 29 motion/payload tasks (MuJoCo FK, known payload gravity; Worst: worst-task mean; SO101 5-DOF vs.\ 6-DOF in Table~\ref{tab:our_hardware}). Classical SysID fits armature and directional load friction (9/joint) via finite-diff ID ($L{=}0$); Analytic fric.\ adds directional static bounds (20/joint) in~\eqref{eq:momentum_integral}--\eqref{eq:box_qp}. $F_z$: sliding MAE (20.6\%/30.1\% frames; no force labels). $^*$Reported~\cite{dou2026neuralactuator} (500/600 steps; ours 0.20$^\circ$/0.13$^\circ$/0.15$^\circ$, 23--25$\times$ lower). Ckpt: telemetry weights. Unseen: 0/200~g (SO101), 0~g (OMX).}
\label{tab:mit_benchmark}
\renewcommand{\arraystretch}{0.88}
\setlength{\tabcolsep}{2.5pt}
\footnotesize
\begin{tabular*}{\textwidth}{@{\extracolsep{\fill}}llccccccc@{}}
\toprule
 & & & & \multicolumn{2}{c}{\textbf{Joint MAE ($^\circ$)}} & \multicolumn{2}{c}{\textbf{EE MAE (mm)}} & \textbf{$F_z$ MAE} \\
\cmidrule(lr){5-6}\cmidrule(lr){7-8}
\textbf{Benchmark} & \textbf{Method} & \textbf{Telem.} & \textbf{Params} & \textbf{Mean} & \textbf{Worst} & \textbf{Mean} & \textbf{Worst} & \textbf{Slide (N)} \\
\midrule
\textbf{SO101 (Public~\cite{dou2026neuralactuator})} & No friction (ablation) & No & 0 & 1.51 & 2.10 & 14.29 & 27.56 & 1.33 \\
(10 tasks, 0--500~g) & Classical SysID (load-fric.) & No & 45 & 0.47 & 0.74 & 4.98 & 13.64 & 0.56 \\
 & NeuralActuator (Reported$^*$/Ckpt) & Yes & 1.44M & 5.06$^*$/1.00 & 1.51 & 8.74 & 19.13 & 0.41 \\
 & ActuatorTwin (Analytic fric.) & No & 100 & 0.21 & 0.40 & 2.27 & \textbf{4.00} & 0.37 \\
 & ActuatorTwin (Unseen load) & No & 2.2k & 0.24 & 0.60 & 3.73 & 11.99 & 0.58 \\
 & \textbf{ActuatorTwin} & \textbf{No} & \textbf{2.2k} & \textbf{0.17} & \textbf{0.35} & \textbf{2.08} & 5.48 & \textbf{0.32} \\
\midrule
\textbf{OMX No-Load} & No friction (ablation) & No & 0 & 0.84 & 1.42 & 7.49 & 12.34 & -- \\
(10 tasks, 0~g) & Classical SysID (load-fric.) & No & 36 & 0.26 & 0.35 & 1.85 & 2.89 & -- \\
 & NeuralActuator (Reported$^*$/Ckpt) & Yes & 2$\times$1.44M & 3.05$^*$/0.33 & 0.80 & 2.47 & 6.38 & -- \\
 & ActuatorTwin (Analytic fric.) & No & 80 & 0.17 & 0.44 & 1.37 & 3.28 & -- \\
 & \textbf{ActuatorTwin} & \textbf{No} & \textbf{1.8k} & \textbf{0.14} & \textbf{0.27} & \textbf{1.20} & \textbf{2.14} & -- \\
\midrule
\textbf{OMX Weight} & No friction (ablation) & No & 0 & 0.89 & 1.35 & 9.32 & 18.70 & 1.08 \\
(9 tasks, 0--500~g) & Classical SysID (load-fric.) & No & 36 & 0.20 & 0.35 & 1.87 & 3.39 & 0.48 \\
 & NeuralActuator (Reported$^*$/Ckpt) & Yes & 1.44M & 3.58$^*$/0.53 & 0.67 & 4.17 & 5.58 & 0.35 \\
 & ActuatorTwin (Analytic fric.) & No & 80 & 0.19 & 0.27 & 2.12 & 4.02 & 0.35 \\
 & ActuatorTwin (Unseen load) & No & 1.8k & 0.32 & 0.69 & 2.63 & 4.54 & 0.73 \\
 & \textbf{ActuatorTwin} & \textbf{No} & \textbf{1.8k} & \textbf{0.15} & \textbf{0.26} & \textbf{1.60} & \textbf{2.99} & \textbf{0.33} \\
\bottomrule
\end{tabular*}
\end{table*}

\emph{Dynamic friction.} During sliding, the dynamic network outputs $B_{\mathrm{dyn},j} = \mathrm{MLP}_j^{\mathrm{dyn}}(z_j, |\dot{q}_j|) \ge 0$, capturing velocity-dependent friction including viscous damping. Over any unidirectional sliding window $[t_a, t_b] \in \mathcal{W}_j$ with $|\dot{q}_j| > v_{\mathrm{slide}}$, the motion direction $\sigma_j = \mathrm{sign}(\dot{q}_j)$ is constant and friction opposes motion, so $f_{\mathrm{fric},j}(t) = \sigma_j\,\mathrm{MLP}_j^{\mathrm{dyn}}\big(z_j(t), |\dot{q}_j(t)|\big)$ in~\eqref{eq:master_dynamics}. Integrating this relation over $[t_a, t_b]$ lets us train $\mathrm{MLP}_j^{\mathrm{dyn}}$ directly from $I_j(t)$ in~\eqref{eq:integral_denoise} with the Huber loss
\begin{equation}
\begin{aligned}
\mathcal{L}_{\mathrm{dyn},j}
&= \frac{1}{|\mathcal{W}_j|} \sum_{[t_a, t_b] \in \mathcal{W}_j}
   \mathrm{Huber}_\delta\!\big(\bar{B}_{\mathrm{dyn},j} - \bar{y}_j\big), \\
\bar{B}_{\mathrm{dyn},j}
&= \frac{1}{t_b - t_a}\int_{t_a}^{t_b} \mathrm{MLP}_j^{\mathrm{dyn}}\big(z_j(t), |\dot{q}_j(t)|\big)\,\mathrm{d}t, \\
\bar{y}_j
&= \frac{\sigma_j\big(I_j(t_b) - I_j(t_a)\big)}{t_b - t_a}.
\end{aligned}
\label{eq:window_sup}
\end{equation}

\emph{Static friction.} Unlike sliding, a resting joint does not directly expose its friction limit; it obeys the inequality $-B_{\mathrm{st},j}^- \le f_{\mathrm{fric},j} \le B_{\mathrm{st},j}^+$, with asymmetric breakaway limits $(B_{\mathrm{st},j}^+, B_{\mathrm{st},j}^-) = \mathrm{MLP}_j^{\mathrm{st}}(z_j) \ge 0$ conditioned on prior direction $\sigma_j$. As illustrated in Fig.~\ref{fig:static_dynamic}, averaging $I_j(t)$ from~\eqref{eq:integral_denoise} over short sub-windows $[t_a, t_b]$ throughout each resting interval gives local held torques $\tau_{\mathrm{hold}} = |I_j(t_b) - I_j(t_a)| / (t_b - t_a)$ in direction $s = \mathrm{sign}(I_j(t_b) - I_j(t_a))$, which imply only $B_{\mathrm{st},j}^s(z_j) \ge \tau_{\mathrm{hold}}$. In contrast, a short pre-breakaway window $[t_{\mathrm{brk}} - \Delta_w, t_{\mathrm{brk}}]$ gives $\tau_{\mathrm{brk}} = s\big(I_j(t_{\mathrm{brk}}) - I_j(t_{\mathrm{brk}} - \Delta_w)\big) / \Delta_w$ and directly yields $B_{\mathrm{st},j}^s(z_j) = \tau_{\mathrm{brk}}$. Accordingly, we train $\mathrm{MLP}_j^{\mathrm{st}}$ with a Huber loss matching breakaway torques on $\mathcal{D}_{\mathrm{brk}}$, a one-sided penalty enforcing $B_{\mathrm{st},j}^s(z_j) \ge \tau_{\mathrm{hold}}$ on held states $\mathcal{D}_{\mathrm{hold}}$, and a small regularization term $\lambda_{\mathrm{reg}}$ so holds do not inflate the static deadband:
\begin{equation}
\begin{aligned}
\mathcal{L}_{\mathrm{st},j}
&= \frac{1}{|\mathcal{D}_{\mathrm{brk}}|} \sum_{\mathcal{D}_{\mathrm{brk}}}
   \mathrm{Huber}_\delta\!\big(B_{\mathrm{st},j}^s(z_j) - \tau_{\mathrm{brk}}\big) \\
&\quad + \frac{w_{\mathrm{h}}}{|\mathcal{D}_{\mathrm{hold}}|} \sum_{\mathcal{D}_{\mathrm{hold}}}
   \max\!\big(0,\, \tau_{\mathrm{hold}} - B_{\mathrm{st},j}^s(z_j)\big)^2 \\
&\quad + \frac{\lambda_{\mathrm{reg}}}{|\mathcal{D}_{\mathrm{hold}}|} \sum_{\mathcal{D}_{\mathrm{hold}}}
   \big(B_{\mathrm{st},j}^+(z_j) + B_{\mathrm{st},j}^-(z_j)\big).
\end{aligned}
\label{eq:static_loss}
\end{equation}

\emph{Coupled stick-slip step.} In Fig.~\ref{fig:peeling}(e), once both networks are trained, each step $\Delta t$ updates velocity via $\dot{q}_{t+1} = \Delta t\,M(q)^{-1}(d - f_{\mathrm{fric}})$, where $M(q) = M_{\mathrm{URDF}}(q) + \mathrm{diag}(\hat{a})$ and $d = \tau_{\mathrm{act}} - C(q,\dot{q})\dot{q} - \hat{g}(q) + \frac{1}{\Delta t}M(q)\dot{q}$. Combining a zero-velocity stick-slip band~\cite{Karnopp_1985} with the maximum dissipation principle~\cite{Stewart_1996,Todorov_2012}, $f_{\mathrm{fric}}$ solves the free-space Box-QP
\begin{equation}
\begin{aligned}
B_j^{\pm} &=
\begin{cases}
B_{\mathrm{st},j}^{\pm}, & |\dot{q}_j| \le v_{\mathrm{lo}}, \\
B_{\mathrm{dyn},j}, & |\dot{q}_j| > v_{\mathrm{lo}},
\end{cases} \\
f_{\mathrm{fric}} &= \arg\min_{-B_j^- \le f_j \le B_j^+} \;\tfrac{1}{2}(f - d)^\top M(q)^{-1} (f - d).
\end{aligned}
\label{eq:box_qp}
\end{equation}
In free space, \eqref{eq:box_qp} yields exact sticking ($\dot{q}_{t+1} = 0$) when $-B_j^- \le d_j \le B_j^+$ and otherwise resolves coupled stick-slip under $M(q)$. With MuJoCo's joint friction off, $\tau_{\mathrm{act}} - f_{\mathrm{fric}}$ drives the engine to resolve external contacts.

\subsection{Residual Diagnostics and Domain Randomization}
\label{sec:residual_dr}
After subtracting gravity, armature, and learned friction, we inspect residual $\epsilon$ on validation data. In Fig.~\ref{fig:peeling}(c)--(d), once pose, speed, and direction biases vanish and $\epsilon$ becomes near-zero-mean jitter, we stop adding deterministic terms.

To handle unmodeled residuals at deployment, we inject bounded zero-mean Gaussian torque noise $\delta\tau \sim \mathcal{N}(0, \mathrm{diag}(\sigma^2))$ per control step during training, setting each joint's $\sigma$ from its validation residual (Fig.~\ref{fig:peeling}(d)). Unlike broad DR, this covers actuator uncertainty without conservative control. Each frozen model then supports force sensing, transfer, and failure replay.

\section{Results}
\label{sec:results}

\begin{figure*}[t]
\centering
\includegraphics[width=\textwidth]{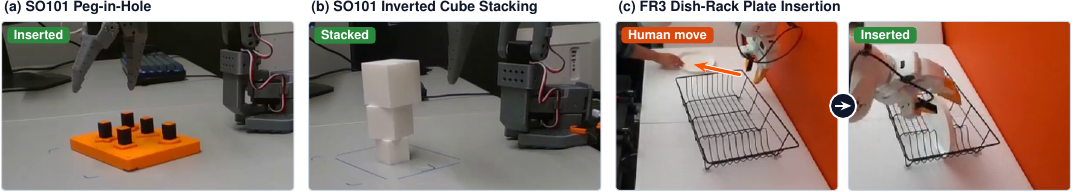}
\caption{\textbf{Real-robot deployment and post-fix execution using one frozen model per arm.} (a)~SO101 five-shape peg-in-hole (5/5 in 406~s); (b)~SO101 inverted cube stacking after diagnosis; (c)~Franka Research~3 plate insertion after offline diagnosis (8/8; recovery from human move).}
\label{fig:real_deploy}
\end{figure*}

We implement ActuatorTwin in C++ and Python and run all rollouts in MuJoCo using nominal URDF or CAD inertias. On the servo arms, we omit $K_d$ in~\eqref{eq:iface_pos} (absorbed into dynamic friction) and apply OMX's 0.5~rad/s firmware velocity limit. We evaluate a 7-DOF FR3 (1~kHz), a 6-DOF SO101 (50~Hz), and public SO101/OMX benchmarks~\cite{dou2026neuralactuator} on fidelity/force sensing (Section~\ref{sec:res_fidelity}) and transfer/diagnosis (Section~\ref{sec:res_transfer}).

\subsection{Rollout Fidelity and Force Estimation}
\label{sec:res_fidelity}

Table~\ref{tab:mit_benchmark} evaluates open-loop test rollouts on all 29 public motion/payload tasks~\cite{dou2026neuralactuator} under MAE. Trained in under 1~min on CPU without telemetry, ActuatorTwin beats NeuralActuator's checkpoints on all 29 tasks (up to 5.9$\times$ lower mean, 4.3$\times$ worst). Our analytical baseline uses a directional Coulomb-viscous load law $c_0{+}c_v|\dot{q}|{+}c_l^+[\sigma\tau_{\mathrm{load}}]_+{+}c_l^-[{-}\sigma\tau_{\mathrm{load}}]_+$ per $\sigma$~\cite{Armstrong_H_louvry_1994,Olsson_1998,Duclusaud_2025}. Fitting this 36--45-parameter law via finite-difference ID in native MuJoCo (\emph{Classical SysID}) beats NeuralActuator on rollouts while trailing on $F_z$; placing it inside~\eqref{eq:momentum_integral}--\eqref{eq:box_qp} with load-dependent static bounds (\emph{Analytic fric.}) halves SO101 error (0.47$^\circ$ to 0.21$^\circ$). Our compact MLPs further improve every mean and $F_z$ metric across all 4 seeds (max std $\le 0.008^\circ$, $0.15$~mm, $0.004$~N) and every OMX worst metric ($-$25\% OMX Weight EE, $-$35--37\% OMX No-Load worst; only SO101 worst EE favors analytic at 4.00 vs.\ 5.48~mm). Via analytical payload gravity, unloaded OMX transfers zero-shot with lower mean rollout error than all-payload checkpoints.

\emph{Force estimation without force labels.} Adding $\tau_{\mathrm{ext}}{=}{-}J^\top f_{\mathrm{ext}}$ to~\eqref{eq:master_dynamics} yields a momentum-observer~\cite{DeLuca_2005} balance $M\ddot{q}{+}C\dot{q}{+}\hat{g}(q){+}f_{\mathrm{fric}}{+}\tau_{\mathrm{ext}}{=}\tau_{\mathrm{act}}$, inverted causally via~\eqref{eq:integral_denoise} without force labels or live telemetry (Table~\ref{tab:mit_benchmark}). When a load-bearing joint slides unidirectionally ($|\dot{q}_j|{>}v_{\mathrm{lo}}$), $f_{\mathrm{fric},j}{=}\sigma_j B_{\mathrm{dyn},j}(f_z)$ is evaluated with $\tau_{\mathrm{load},j}{=}\hat{g}_j(q){-}J_{z,j}f_z$ in $\mathrm{MLP}_j^{\mathrm{dyn}}$; minimizing the coupled sliding-joint torque residual over $f_z{\le}0$ from measured $(q,u)$ cuts $F_z$ MAE to 0.32 and 0.33~N (3.2$\times$--4.1$\times$ below frictionless), beating rollout-state supervised NeuralActuator (0.41 and 0.35~N) on identical frames. At rest ($\dot{q}{=}\ddot{q}{=}0$), $\hat{g}(q){+}f_{\mathrm{fric}}{+}\tau_{\mathrm{ext}}{=}\tau_{\mathrm{act}}$ with $f_{\mathrm{fric}}\in[-B_{\mathrm{st}}^-,B_{\mathrm{st}}^+]$ is underdetermined from $(q,u)$ alone, so we omit deadband estimates; telemetry-fed NeuralActuator nevertheless achieves 0.23 and 0.24~N overall, far lower than both our sliding error and its own.

\begin{table}[b]
\centering
\caption{\textbf{Physical hardware rollout accuracy.} Unloaded mean per-run EE RMSE (parameter counts in parentheses). FR3: 2-seed mean over 15 closed-loop validation rollouts without state resets. SO101: fingertip EE RMSE over 78 arm runs; across all 91 runs (incl.\ 13 gripper-only), joint RMSE drops from $1.75^\circ$ to $0.18^\circ$ ($0.087^\circ$ gripper).}
\label{tab:our_hardware}
\renewcommand{\arraystretch}{0.91}
\setlength{\tabcolsep}{0.5pt}
\footnotesize
\begin{tabular*}{\columnwidth}{@{\extracolsep{\fill}}llcc@{}}
\toprule
\textbf{Platform (Interface)} & \textbf{Model} & \textbf{EE RMSE (mm)} & \textbf{Gain} \\
\midrule
\textbf{Franka FR3 (7-DOF)} & Nominal & 10.8 & 1.0$\times$ \\
(1~kHz closed, 15 val) & + Grav.\ \& Arm. & 6.4 & 1.7$\times$ \\
 & \textbf{ActuatorTwin (3.0k)} & \textbf{0.86} & \textbf{12.6$\times$} \\
\midrule
\textbf{SO101 (Ours, 6-DOF)} & Nominal & 9.03 & 1.0$\times$ \\
(50~Hz open, 78 runs) & + Grav.\ \& Arm. & 8.52 & 1.1$\times$ \\
 & \textbf{ActuatorTwin (2.6k)} & \textbf{0.75} & \textbf{12.0$\times$} \\
\bottomrule
\end{tabular*}
\end{table}

Table~\ref{tab:our_hardware} evaluates our arms from task-free motions (1--12~min CPU): learned friction cuts 46--147~s rollouts to sub-mm RMSE.

\subsection{Multi-Task Transfer and Failure Diagnosis}
\label{sec:res_transfer}

All tasks below use one frozen model per robot and no real-world task training data (Figs.~\ref{fig:teaser}(b)--(c), \ref{fig:real_deploy}).

\textbf{SO101 Five-Shape Peg-in-Hole.} Tight-tolerance insertion magnifies joint friction deadbands: releasing the star peg too high causes it to catch the rim and tip beside its hole, a failure faithfully reproduced by ActuatorTwin from logged policy commands (Fig.~\ref{fig:teaser}(b), right). Lowering the release height exploits the chamfer for passive self-alignment, completing 5/5 continuous assembly in 406~s (Fig.~\ref{fig:real_deploy}(a)).

\textbf{SO101 Inverted Cube Stacking.} Replaying an inverted three-cube stack (3--5~cm) in ActuatorTwin reproduces the top cube toppling off the tower (Fig.~\ref{fig:teaser}(b), left) and exposes why face-aligned placement is fragile under joint stiction: small center-of-mass offsets quickly exceed the narrow support margin. Rotating the upper cubes by 45$^\circ$ restores robustness and yields a stable hardware tower (Fig.~\ref{fig:real_deploy}(b)).

\textbf{Franka FR3 Plate Insertion.} A dish-rack insertion policy trained purely in simulation with residual randomization (Section~\ref{sec:residual_dr}) initially stalled on hardware deployment, probing rack tines without releasing the plate. Because nominal simulation already incurs 10.8~mm tracking error (Table~\ref{tab:our_hardware}), it confounds actuator lag with extrinsic offsets; locking actuator error to 0.86~mm ruled out dynamics drift, isolated a 10--20~mm camera-to-sim alignment bug, and reproduced the probing failure upon re-registration (Fig.~\ref{fig:teaser}(c)). Fixing this bug and updating the policy achieved 8/8 real-world successes, even under human intervention (Fig.~\ref{fig:real_deploy}(c)).

\section{Conclusion and Limitations}
\label{sec:conclusion}

ActuatorTwin recovers reusable joint dynamics from commands and encoders. Mapping torque- and position-controlled arms into one torque domain separates gravity, integrated rotor inertia, and asymmetric stick-slip friction for a coupled Box-QP solver, with validation residuals setting Gaussian DR. Across FR3, SO101, and OMX, one frozen model enables millimeter rollouts, unseen-payload and task transfer, sliding force sensing, and diagnosis.

\emph{Limitations.}
We model joint actuators with nominal URDF/CAD inertias; accuracy degrades under link compliance, large unknown payloads, or underdetermined deadbands.

\bibliographystyle{plainnat}
\bibliography{references}

\end{document}